\pdfoutput=1
\documentclass[conference]{IEEEtran}
\renewcommand{\IEEEkeywordsname}{Keywords}
\usepackage[T1]{fontenc}
\usepackage{cite}
\usepackage{amsmath,amssymb,amsfonts}
\usepackage{graphicx}
\usepackage{textcomp}
\usepackage[table]{xcolor}
\usepackage{booktabs}
\usepackage{tabularx}
\definecolor{avgshade}{gray}{0.94}
\newcolumntype{A}{>{\columncolor{avgshade}}c}
\usepackage[hidelinks]{hyperref}
\hypersetup{
  pdfauthor={Jinrui Fang, Mingke Tian, Zijie Liu, Zihao Zhu, Zhiwen Fan, Ying Ding, Song Wang, Gengwei Zhang, Tianlong Chen},
  pdftitle={BioGait: Biomechanically Informed Spatiotemporal Representation for Parkinsonian Gait Assessment},
  pdfsubject={},
  pdfkeywords={}
}

\begin{document}

\title{BioGait: Biomechanically Informed Spatiotemporal Representation for Parkinsonian Gait Assessment}
\author{\IEEEauthorblockN{Jinrui Fang\textsuperscript{1},
Mingke Tian\textsuperscript{2},
Zijie Liu\textsuperscript{3},
Zihao Zhu\textsuperscript{4},
Zhiwen Fan\textsuperscript{4},\\
Ying Ding\textsuperscript{1},
Song Wang\textsuperscript{5},
Gengwei Zhang\textsuperscript{3},
Tianlong Chen\textsuperscript{3,\textdagger}}
\IEEEauthorblockA{\textsuperscript{1}The University of Texas at Austin, Austin, TX, USA\\
\textsuperscript{2}Emory University, Atlanta, GA, USA\\
\textsuperscript{3}University of North Carolina at Chapel Hill, Chapel Hill, NC, USA\\
\textsuperscript{4}Texas A\&M University, College Station, TX, USA\\
\textsuperscript{5}University of Central Florida, Orlando, FL, USA\\
\textsuperscript{\textdagger}Corresponding author}}
\maketitle

\begin{abstract}
Automated Parkinsonian gait scoring must accommodate differences in patient populations and recording conditions to support assessment across institutions. Pretrained motion encoders provide reusable representations, while biomechanical measurements explicitly describe gait properties relevant to severity assessment. We propose BioGait, which uses these measurements to guide the adaptation of pretrained motion features for Unified Parkinson's Disease Rating Scale (UPDRS) gait-score prediction. BioGait extracts 13 time-varying measurements of pelvis, foot, arm, and postural motion from reconstructed body sequences. These measurements generate feature-wise scales and offsets for residual adaptation, with alignment matched to each encoder's output. Encoder parameters remain fixed while the adaptation modules and classifier are trained. We evaluate BioGait retrospectively across four independently collected institutional cohorts and seven encoders under within-cohort, single-source transfer, and leave-one-cohort-out protocols. Averaged across encoders and protocols, BioGait improves three- and four-class macro-F1 by 8.02 and 6.51 percentage points over matched baselines. The largest gains occur in single-source transfer, where all seven encoders improve and the mean gains reach 14.28 and 11.62 points, respectively. An adapter-only control with POTR further supports the contribution of gait conditioning beyond residual adaptation alone. These findings support explicit biomechanical measurements as conditioning inputs for transferring pretrained motion representations to clinical gait scoring.

\end{abstract}


\section{Introduction}
\label{sec:introduction}
For automated Parkinsonian gait scoring to support assessment across institutions, models must recognize walking impairment under changes in patient populations and recording conditions. Clinicians assess walking impairment in Parkinson's disease (PD) using the gait items of the Unified Parkinson's Disease Rating Scale (UPDRS) and its Movement Disorder Society revision (MDS-UPDRS)~\cite{fahn1987updrs,goetz2008mdsupdrs}. Video-based models seek to estimate these scores from recorded movement~\cite{lu2020vision,han2026deep}. Available cohorts differ in patient composition, camera geometry, and acquisition procedures~\cite{adeli2025carepd}. Evaluation on new patients from the same cohort therefore leaves unresolved whether a scoring model transfers to another clinical collection setting.

Pretrained motion encoders offer reusable representations learned through tasks such as pose recovery and motion generation~\cite{zhu2023motionbert,guo2024momask}. A supervised classifier can associate these representations with gait scores, although the pretraining objectives do not explicitly relate movement patterns to clinical gait severity. Existing benchmarks evaluate encoder features and engineered gait descriptors as separate predictors~\cite{adeli2024benchmarking,adeli2025carepd}. Both describe the same underlying walk: encoder features capture learned motion patterns, while descriptors make quantities such as foot clearance and arm displacement explicit. Their separate evaluation leaves open how these measurements could guide the adaptation of pretrained features.

We investigate whether explicit gait measurements can guide the adaptation of pretrained motion features for clinical scoring across cohorts. Pelvis velocity, foot clearance, arm displacement, and posture describe identifiable properties of the same walk represented by the encoder. Conditioning allows these measurements to determine how the motion features are transformed before classification. This provides a concrete way to incorporate gait information into feature adaptation, motivated by prior work on descriptor fusion and biomechanical conditioning~\cite{yang2026multimodal,hu2027bpscm}. We evaluate its effectiveness across cohorts and compare it with alternative integration strategies.

We propose BioGait, a framework for biomechanically guided adaptation of pretrained motion features for UPDRS-gait score prediction. BioGait computes 13 continuous measurements in a common ground and body reference frame, without additional sensors or clinician-provided concept annotations. A conditioner maps these measurements to feature-wise scales and offsets using FiLM's affine formulation~\cite{perez2018film}. The resulting residual updates adapt motion features while preserving each encoder's native pooling and classifier architecture. Measurements are aligned to frame or token outputs, or averaged for clip representations. Gait-score classification trains the adapter, conditioner, and classifier while encoder parameters remain fixed.

We evaluate BioGait retrospectively on four independently collected institutional cohorts from four countries~\cite{adeli2025carepd}, using seven encoders under leave-one-subject-out (LOSO), single-source cross-dataset (Cross), and leave-one-dataset-out (LODO) protocols. All seven encoders improve both macro-F1 metrics under Cross, where the mean three- and four-class gains are 14.28 and 11.62 percentage points. Averaged across encoders and protocols, the gains are 8.02 and 6.51 points. In POTR, conditioning improves on the adapter-only control and the evaluated fusion alternatives under Cross. Ablations and concept replacement distinguish the effects of the conditioning input, integration strategy, temporal detail, auxiliary supervision, and input-group dependence.

Our contributions are:
\begin{itemize}
\item A motion-derived conditioning representation comprising 13 biomechanical measurements in common reference frames for clinical gait scoring.
\item A residual framework that conditions pretrained motion features on these measurements across frame-, token-, and clip-level encoders while keeping encoder parameters fixed.
\item A retrospective evaluation across four institutional cohorts and seven encoders, with matched comparisons and analyses of the adaptation choices and prediction sensitivity.
\end{itemize}

\section{Related Work}
\label{sec:related_work}
\subsection{Clinical Gait Scoring and Biomechanical Descriptors}
\label{sec:related_clinical}

Video-based severity models learn from skeleton dynamics through temporal convolutions~\cite{lu2020vision}, graph convolutions~\cite{sabo2022estimating}, or paired lateral views~\cite{han2026deep}. A vision--skeleton framework additionally fuses appearance and pose features through a temporal encoder~\cite{liu2025vision}.

Biomechanical descriptors enter clinical gait models as supervision, predictors, or additional features. Gholami et al.~\cite{gholami2023automatic} use neurologists' knowledge to turn gait measurements into weak labels for normal or impaired PD gait. As predictors, engineered gait descriptors have been benchmarked alongside pretrained motion encoders for PD severity estimation~\cite{adeli2024benchmarking}; CARE-PD extends this comparison across cohorts using a separate random-forest descriptor baseline~\cite{adeli2025carepd}. For feature integration, a recent cerebral palsy preprint combines clinical descriptors with globally pooled spatiotemporal graph convolutional network (ST-GCN) features through concatenation or gating~\cite{yang2026multimodal}. BioGait uses measured gait properties to condition the adaptation of pretrained motion features.

\subsection{Motion Representations and Temporal Concepts}
\label{sec:related_motion}

Motion encoders learn transferable structure through pose recovery~\cite{zhu2023motionbert}, forecasting~\cite{martinez2021potr,endo2022gaitforemer}, and masked motion generation~\cite{guo2024momask}. Concept-based models provide another way to organize predictive information: bottleneck and embedding models associate prediction with human-specified intermediate concepts~\cite{koh2020concept,zarlenga2022concept}. Extending concept representations over time, MoTIF processes sequences of semantic concept activations with per-concept temporal attention for video classification~\cite{knab2026concepts}. BioGait uses continuous biomechanical measurements computed from reconstructed motion to condition a retained motion-feature pathway. Its concepts serve as numerical adaptation inputs, with group replacement testing prediction sensitivity.

\subsection{Feature Conditioning}
\label{sec:related_concepts}

FiLM introduced a general affine conditioning layer, demonstrated by using a question representation to scale and shift image features~\cite{perez2018film}. Temporal FiLM uses recurrent summaries to modulate convolutional sequence activations~\cite{birnbaum2019temporal}. BP-SCM conditions gait-recognition features on sample-level biomechanical statistics from pressure and inertial sensors~\cite{hu2027bpscm}. BioGait uses measurements from reconstructed body motion to adapt pretrained encoders for clinical gait-score prediction, synchronizing them with feature positions where temporal outputs are available.

\section{Method}
\label{sec:method}
\begin{figure*}[!t]
\centering
\includegraphics[width=\textwidth]{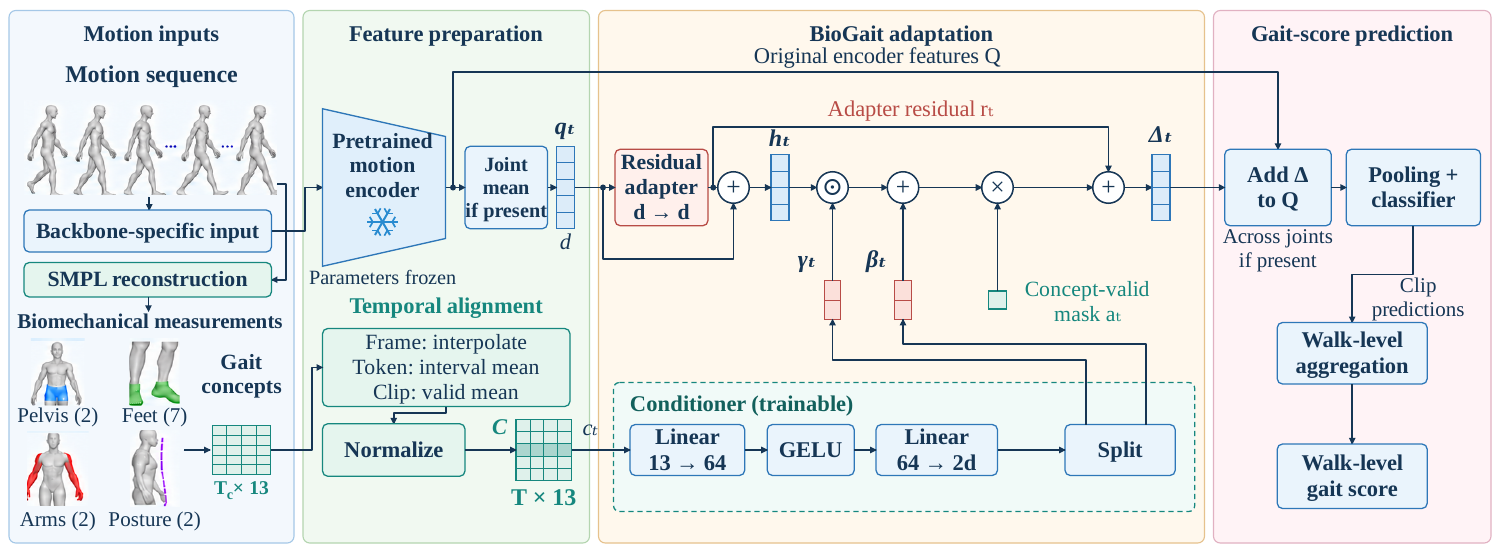}
\caption{BioGait overview. Aligned concepts ($T\times13$, with $T$ feature positions) guide a residual update to pretrained features; the update is broadcast over joints when present. Encoder parameters are fixed, while the adapter, conditioner, and classifier are trained for gait-score prediction.}
\label{fig:overview}
\end{figure*}

BioGait adapts pretrained motion features using biomechanical measurements extracted from the same walk (Fig.~\ref{fig:overview}). A residual adapter first transforms the encoder features. A separate conditioner maps the aligned measurements to feature-wise scales and offsets, which modulate the adapted features before the baseline pooling and classification operations. The following sections define the measurements, their alignment with motion features, and the adaptation objective.

\subsection{Preliminaries and Problem Formulation}
\label{sec:overview}

We predict the scores available in the four study cohorts, $y\in\{0,1,2,3\}$. Each model retains the baseline output classes supported by its training cohorts, as specified in Section~\ref{sec:protocol}. A walk is divided into clips for feature extraction and classification. A pretrained motion encoder with fixed parameters extracts features from each clip. The Skinned Multi-Person Linear (SMPL) parametric body model~\cite{loper2015smpl} supplies joints and foot vertices for 13 biomechanical measurements (Section~\ref{sec:concepts}).

The Unified Parkinson's Disease Rating Scale (UPDRS) assesses symptoms of Parkinson's disease. Its gait item belongs to the motor examination (Part III) and measures walking impairment assessed by a clinician. In the original UPDRS (item 29), a score of 0 indicates normal gait; 1 indicates slower walking, possibly with short, shuffling steps; 2 indicates difficulty walking with little or no assistance; and 3 indicates severe gait impairment requiring assistance~\cite{fahn1987updrs}.

The revised Movement Disorder Society scale (MDS-UPDRS, item 3.10) also assigns 0 to normal gait. Scores 1 (slight) and 2 (mild) distinguish minor from substantial gait impairment while walking independently. Score 3 (moderate) indicates that safe walking requires a device such as a cane or walker, without assistance from another person~\cite{goetz2008mdsupdrs}. Both scales range from 0 to 4.

For one feature stream, let $q_{ijt}\in\mathbb R^d$ denote a motion feature at position $t$ of clip $j$ from walk $i$, and let $c_{ijt}\in\mathbb R^K$ be its aligned, standardized vector of $K=13$ concepts. Here, $d$ is the feature dimension, and $i$, $j$, and $t$ index walks, clips, and feature positions. A position represents a frame, an encoder token, or the whole clip, depending on the backbone. For encoders with a joint dimension, $q_{ijt}$ is the mean feature across joints.

\subsection{Gait Concept Extraction}
\label{sec:concepts}

We define gait concepts as biomechanical measurements computed from reconstructed body motion. The measurement set covers progression through pelvis velocity; foot clearance, motion, and placement; bilateral arm swing; and trunk and heading changes. These are operational definitions of established gait quantities, informed by the descriptors in CARE-PD~\cite{adeli2025carepd}. We compute them without gait-event annotation, first at each reconstructed frame and then at the encoder's temporal resolution. Together, they form a 13-dimensional concept vector.

\subsubsection{Motion Reconstruction and Reference Frame}
We resample the supplied SMPL pose, translation, and body-shape parameters to a common frame rate and reconstruct the body joints and mesh using SMPL~\cite{loper2015smpl}. The measurements use smoothed joint positions and three landmarks on each foot: the heel and the two toe vertices. Velocities are obtained by differentiating positions with respect to time.

We express motion relative to the ground and walking direction. We first fit a ground plane to slowly moving foot landmarks. Let $\mathbf r\in\mathbb R^3$ denote a spatial point, $\mathbf n\in\mathbb R^3$ the plane's upward-pointing unit normal, and $d_g\in\mathbb R$ its scalar offset parameter. Points on the plane satisfy $\mathbf n^\top\mathbf r+d_g=0$. The signed distance $\mathbf n^\top\mathbf r+d_g$ is positive above the ground. The principal direction of the projected pelvis trajectory defines a forward unit vector $\mathbf f$, oriented along the net displacement. When displacement is below 0.05 m, the median body-facing direction provides a fallback. The lateral unit vector is $\boldsymbol\ell=\mathbf n\times\mathbf f$. At each frame, the projected left-to-right hip axis crossed with $\mathbf n$ gives the body-facing unit vector $\mathbf b_t$, with its sign oriented to agree with $\mathbf f$ over the walk.

\subsubsection{Biomechanical Measurements}
Let $\mathbf p_a(t)\in\mathbb R^3$ denote the position of joint $a$ at time $t$, and let a dot denote differentiation with respect to physical time, evaluated at each frame. We construct four groups of measurements from the reconstructed geometry.

Pelvis motion is described by the forward velocity $v_f(t)$ and lateral velocity $v_\ell(t)$:
\begin{equation*}
v_f(t)=\dot{\mathbf p}_{\mathrm{pelvis}}(t)^\top\mathbf f,
\qquad
v_\ell(t)=\dot{\mathbf p}_{\mathrm{pelvis}}(t)^\top\boldsymbol\ell.
\end{equation*}
Thus, $\mathbf z_t^{\mathrm{pelv}}=[v_f(t),v_\ell(t)]^\top\in\mathbb R^2$.

For each foot $s\in\{L,R\}$, where $L$ and $R$ denote the left and right sides, let $h_s(t)$ be its clearance above the ground and $v_s(t)$ its speed. Let $\mathcal R_s(t)$ be the set of its three landmark positions and $\bar{\mathbf r}_s(t)$ their mean position. We compute
\begin{equation*}
\begin{aligned}
h_s(t)&=\max\left\{0,\min_{\mathbf r\in\mathcal R_s(t)}
                 (\mathbf n^\top\mathbf r+d_g)\right\},\\
v_s(t)&=\lVert\dot{\bar{\mathbf r}}_s(t)\rVert_2.
\end{aligned}
\end{equation*}
Using fixed height and speed scales $h_0>0$ and $v_0>0$, we define the foot-contact score $\kappa_s(t)$ as
\begin{equation*}
\kappa_s(t)=\exp\left\{-\frac12\left[\frac{h_s(t)}{h_0}\right]^2
                         -\frac12\left[\frac{v_s(t)}{v_0}\right]^2\right\}.
\end{equation*}
This heuristic is high for a low, slowly moving foot; it is not a calibrated probability. Let $\mathbf r_{s,\mathrm{heel}}(t)$ denote the heel position. We add the signed forward heel separation
\begin{equation*}
\Delta_h(t)=[\mathbf r_{L,\mathrm{heel}}(t)
             -\mathbf r_{R,\mathrm{heel}}(t)]^\top\mathbf f.
\end{equation*}
This measures relative foot placement rather than stride length. The seven foot channels are:
\begin{equation*}
\begin{aligned}
\mathbf z_t^{\mathrm{foot}}=
\big[&h_L(t),h_R(t),v_L(t),v_R(t),\\
     &\kappa_L(t),\kappa_R(t),\Delta_h(t)\big]^\top\in\mathbb R^7.
\end{aligned}
\end{equation*}

Arm swing is represented by the signed wrist position relative to the shoulder along the body-facing direction. For each side $s$, let $\mathbf p_{s,\mathrm{wrist}}(t)$ and $\mathbf p_{s,\mathrm{shoulder}}(t)$ denote the wrist and shoulder positions. Their signed forward displacement $w_s(t)$ is
\begin{equation*}
w_s(t)=[\mathbf p_{s,\mathrm{wrist}}(t)
        -\mathbf p_{s,\mathrm{shoulder}}(t)]^\top\mathbf b_t.
\end{equation*}
The left and right measurements form the two-dimensional arm feature $\mathbf z_t^{\mathrm{arm}}=[w_L(t),w_R(t)]^\top$.

Posture and heading are described by trunk inclination $\vartheta_t$ and body-heading angular velocity $\Omega_t$. Let $\widehat{\mathbf u}_t$ be the unit vector from pelvis to neck, and let $\bar\varphi_t$ be the smoothed, temporally unwrapped heading angle of $\mathbf b_t$ in the ground plane, measured in radians. We compute
\begin{equation*}
\vartheta_t=\frac{180}{\pi}\arccos(\widehat{\mathbf u}_t^\top\mathbf n),
\qquad
\Omega_t=\frac{180}{\pi}\frac{d\bar\varphi_t}{dt}.
\end{equation*}
Inclination captures the magnitude of both forward and lateral tilt, while heading velocity describes changes in body orientation. These form the two-dimensional feature $\mathbf z_t^{\mathrm{post}}=[\vartheta_t,\Omega_t]^\top$. Distances are measured in meters, velocities in meters per second, inclination in degrees, and heading velocity in degrees per second.

Concatenating the four groups gives the concept feature at each reconstructed frame:
\begin{equation*}
\mathbf z_t=
\begin{bmatrix}
\mathbf z_t^{\mathrm{pelv}}\\
\mathbf z_t^{\mathrm{foot}}\\
\mathbf z_t^{\mathrm{arm}}\\
\mathbf z_t^{\mathrm{post}}
\end{bmatrix}
\in\mathbb R^{13}.
\end{equation*}
For a walk with $T_c$ reconstructed frames, stacking these vectors as rows gives the concept sequence $\mathbf Z=[\mathbf z_1,\ldots,\mathbf z_{T_c}]^\top\in\mathbb R^{T_c\times13}$.

\subsubsection{Temporal Alignment and Normalization}
We align $\mathbf Z$ with the motion features using the original timestamps, including offsets introduced by cropping and downsampling. Frame features use interpolated measurements at their timestamps. For token features, measurements are averaged over each encoder-stride interval.

Let $\bar{\mathbf z}_{ijt}\in\mathbb R^{13}$ denote the aligned concept feature at motion position $t$ of clip $j$ from walk $i$. For channel $k$, let $\mu_k$ and $\sigma_k$ be the mean and standard deviation across frames of unique original training walks. Near-zero standard deviations are replaced by one. Writing $\bar z_{ijt,k}$ and $c_{ijt,k}$ for the $k$th components before and after standardization, we compute
\begin{equation*}
c_{ijt,k}=\frac{\bar z_{ijt,k}-\mu_k}{\sigma_k},
\qquad k=1,\ldots,13.
\end{equation*}
Each valid position pairs $c_{ijt}\in\mathbb R^{13}$ with $q_{ijt}\in\mathbb R^d$.

With $T_{ij}$ encoder positions, the clip concept sequence is
\begin{equation*}
\mathbf C_{ij}=[c_{ij1},\ldots,c_{ijT_{ij}}]^\top\in\mathbb R^{T_{ij}\times13}.
\end{equation*}

For an encoder that returns one feature per clip, we average the concepts over valid positions and set $T_{ij}=1$. Let $m_{ijt}\in\{0,1\}$ indicate a valid motion position and $a_{ijt}\in\{0,1\}$ indicate a position with both motion and concept values, with $a_{ijt}\leq m_{ijt}$. Padding is excluded from pooling. Positions without concept coverage receive no conditioning increment; their unconditioned adapted features remain available to the classifier.

\subsection{Concept-Conditioned Feature Adaptation}
\label{sec:conditioning}

We first apply a residual adapter $R_{\theta}:\mathbb R^d\rightarrow\mathbb R^d$, with trainable parameters $\theta$, to obtain
\begin{equation*}
h_{ijt}=q_{ijt}+R_{\theta}(q_{ijt}).
\end{equation*}
A conditioner $F_{\phi}$ with trainable parameters $\phi$ maps the concept vector to residual scales $\gamma_{ijt}\in\mathbb R^d$ and offsets $\beta_{ijt}\in\mathbb R^d$:
\begin{equation*}
(\gamma_{ijt},\beta_{ijt})=F_{\phi}(c_{ijt}).
\end{equation*}
Using FiLM's affine transformation~\cite{perez2018film}, we apply a residual update conditioned on the aligned biomechanical measurements:
\begin{equation}
\widetilde h_{ijt}=h_{ijt}
 +a_{ijt}(\gamma_{ijt}\odot h_{ijt}+\beta_{ijt}),
\label{eq:increment}
\end{equation}
where $\odot$ denotes element-wise multiplication. The mask $a_{ijt}$ restricts conditioning to positions with concept coverage. The adapter and conditioner's output layers are initialized to zero, so the module initially preserves the baseline features.

We retain each encoder's original pooling operation and classification head. The feature update shown in Fig.~\ref{fig:overview} is $\Delta_{ijt}=\widetilde h_{ijt}-q_{ijt}$. For encoders with joint-level outputs, this update is added to every joint feature at the same temporal position, preserving the original joint and temporal pooling. Let $\widetilde Q_{ij}$ denote the complete adapted encoder output for a clip and $m_{ij}$ its validity mask. A head $H_{\omega}$, with trainable parameters $\omega$, produces clip logits $\ell_{ij}$ and class probabilities $p_{ij}$:
\begin{equation}
\ell_{ij}=H_{\omega}(\widetilde Q_{ij},m_{ij}),
\qquad p_{ij}=\operatorname{softmax}(\ell_{ij}).
\label{eq:classification}
\end{equation}
Clip and view aggregation follow the baseline configuration (Section~\ref{sec:implementation}).

\subsection{Training Objective}
\label{sec:supervision}

Training uses minibatches of clips, each carrying its walk's gait score. Let $B$ be the number of clips in a minibatch, $b$ index the selected walk--clip pairs, $p_b$ denote the class probabilities from Eq.~\eqref{eq:classification}, and $y_b$ the corresponding score. We minimize
\begin{equation*}
\mathcal L=\mathcal L_{\mathrm{severity}}
\big(\{(p_b,y_b)\}_{b=1}^{B}\big),
\end{equation*}
where $\mathcal L_{\mathrm{severity}}$ is the baseline's classification criterion, including its class weights. Each backbone pair retains the same cross-entropy or focal-loss configuration, as specified in Section~\ref{sec:implementation}.

The loss updates the residual adapter, conditioner, and classifier. The motion encoder parameters remain fixed, with MoMask codebook-state behavior specified in Section~\ref{sec:momask_main}. Score prediction uses both motion features and extracted gait concepts at training and inference.

\section{Experimental Setup}
\label{sec:experiments}
\subsection{Datasets}
\label{sec:dataset}

We use PD-GaM~\cite{adeli2026gaitgen}, BMCLab~\cite{shida2023public}, T-SDU-PD~\cite{adeli2025carepd}, and 3DGait~\cite{wang2023video}, four independently collected cohorts from sites in the UK, Brazil, Canada, and France. We use the anonymized SMPL sequences curated in CARE-PD~\cite{adeli2025carepd}. Counts below precede encoder-specific preprocessing.

\textit{PD-GaM}~\cite{adeli2026gaitgen} contains 1,701 scored walks from 30 participants with PD, derived from PD4T videos collected at the University of Bristol, UK. Participants walked toward and away from a camera recording at 25 frames per second.

\textit{BMCLab}~\cite{shida2023public,adeli2025carepd} contains 781 walks from 23 participants with PD, captured at the Federal University of ABC, Brazil, with 44 optical markers at 150 Hz. Participants walked at a comfortable self-selected speed in ON- and OFF-medication conditions, with scores assigned per participant and condition.

\textit{T-SDU-PD} contains 381 clinician-scored walks from 14 participants selected for diverse parkinsonian gait patterns in a specialized dementia unit in Toronto, Canada~\cite{adeli2025carepd}. A ceiling-mounted camera recorded natural hallway walking at 30 frames per second.

\textit{3DGait}~\cite{wang2023video} contains 90 walks from 43 participants, including individuals with Alzheimer's disease or dementia with Lewy bodies and healthy controls. Videos were recorded in Strasbourg, France, at 30 frames per second on an 8-meter walkway, with MDS-UPDRS gait scores per walk.

The annotations follow the original UPDRS or MDS-UPDRS, depending on the cohort. We retain the provided scores of 0, 1, 2, and 3 as classification targets. After preprocessing, score 3 occurs in 34 PD-GaM walks from two participants and 10 3DGait walks from five participants; it is absent from BMCLab and T-SDU-PD.

\subsection{Evaluation Protocols and Metrics}
\label{sec:protocol}

We use three evaluation protocols to assess performance within and across cohorts~\cite{adeli2025carepd}.

\textit{Within- and cross-dataset evaluation.} Within-dataset evaluation uses leave-one-subject-out (LOSO) cross-validation: one participant is held out for testing, and the remaining participants in the same cohort provide training data. The MoMask comparison retains the released BMCLab training subsets described in Section~\ref{sec:momask_main}. Cross-dataset evaluation (Cross) trains on one cohort and tests on each of the other three.

\textit{Leave-one-dataset-out (LODO).} We train on three cohorts and test on the fourth, repeating this procedure with each cohort held out. This evaluates transfer from multiple training cohorts to a held-out cohort. MoMask retains the released target-cohort normalization described in Section~\ref{sec:momask_main}.

\textit{Metrics.} Our primary metric is macro-F1 over scores 0, 1, and 2. We retain score-3 walks wherever they occur in training or testing. The matched encoder comparisons retain the baseline output dimension: single-cohort models trained on BMCLab or T-SDU-PD predict scores 0--2, while PD-GaM, 3DGait, and LODO models have four outputs. We also report macro-F1 over scores 0--3. Both metrics use the same predictions and all test walks; they differ only in the classes included in the macro-average. Undefined class-specific F1 scores are set to zero. For LOSO and LODO, each cohort's score is computed from all its held-out predictions. For Cross, each target score averages the F1 scores of its three source models. Overall performance is the mean across the four cohorts. We report means and sample standard deviations (SD) across two random seeds.

\begin{table*}[!t]
\caption{Effect of BioGait across motion encoders and evaluation protocols.}
\label{tab:main_results}
\centering
\footnotesize
\setlength{\tabcolsep}{2pt}
\renewcommand{\arraystretch}{1.10}
\begin{tabular*}{\textwidth}{@{\extracolsep{\fill}}lcccA@{\hspace{8pt}}cccA@{}}
\toprule
 & \multicolumn{4}{c}{3-class Macro-F1 (\%)} & \multicolumn{4}{c}{4-class Macro-F1 (\%)} \\
\cmidrule(lr){2-5}\cmidrule(l){6-9}
Method & LOSO & Cross & LODO & Avg & LOSO & Cross & LODO & Avg \\
 & mean (SD) & mean (SD) & mean (SD) & mean & mean (SD) & mean (SD) & mean (SD) & mean \\
\midrule
POTR & 42.67 (1.37) & 17.70 (1.03) & 28.43 (0.28) & 29.60 & 35.81 (0.90) & 13.77 (0.83) & 25.53 (1.21) & 25.04 \\
\quad + BioGait & \textbf{53.34 (1.46)} & \textbf{48.61 (2.48)} & \textbf{40.90 (1.09)} & \textbf{47.62} & \textbf{44.80 (0.71)} & \textbf{37.69 (1.96)} & \textbf{36.03 (0.45)} & \textbf{39.51} \\
\specialrule{0.3pt}{2pt}{2pt}
MixSTE & 53.75 (0.10) & 22.35 (1.18) & 30.07 (0.30) & 35.39 & 46.58 (0.08) & 17.65 (0.86) & 22.55 (0.23) & 28.93 \\
\quad + BioGait & \textbf{56.74 (0.69)} & \textbf{42.06 (0.43)} & \textbf{35.68 (1.63)} & \textbf{44.83} & \textbf{48.54 (0.51)} & \textbf{33.04 (0.33)} & \textbf{27.72 (2.58)} & \textbf{36.43} \\
\specialrule{0.3pt}{2pt}{2pt}
PoseFormerV2 & 49.59 (1.86) & 23.78 (0.13) & 32.84 (0.57) & 35.40 & 41.78 (1.46) & 17.84 (0.10) & 24.63 (0.43) & 28.08 \\
\quad + BioGait & \textbf{51.23 (1.08)} & \textbf{38.74 (0.11)} & \textbf{33.63 (2.42)} & \textbf{41.20} & \textbf{43.55 (1.37)} & \textbf{30.80 (0.00)} & \textbf{26.44 (0.59)} & \textbf{33.60} \\
\specialrule{0.3pt}{2pt}{2pt}
MotionBERT & 53.56 (0.88) & 23.51 (0.07) & 32.49 (2.23) & 36.52 & 45.63 (1.06) & 17.63 (0.05) & 24.37 (1.67) & 29.21 \\
\quad + BioGait & \textbf{57.58 (1.91)} & \textbf{34.55 (1.99)} & \textbf{43.68 (0.56)} & \textbf{45.27} & \textbf{49.26 (1.96)} & \textbf{27.15 (1.48)} & \textbf{32.76 (0.42)} & \textbf{36.39} \\
\specialrule{0.3pt}{2pt}{2pt}
MotionAGFormer-S & \textbf{57.31 (0.12)} & 22.62 (0.86) & 25.38 (0.09) & 35.10 & \textbf{49.53 (0.09)} & 16.97 (0.64) & 19.04 (0.07) & 28.51 \\
\quad + BioGait & 54.09 (0.26) & \textbf{31.80 (0.48)} & \textbf{40.29 (1.04)} & \textbf{42.06} & 46.13 (0.51) & \textbf{26.17 (0.77)} & \textbf{30.22 (0.78)} & \textbf{34.17} \\
\specialrule{0.3pt}{2pt}{2pt}
MotionCLIP & 48.43 (0.87) & 29.04 (0.81) & \textbf{37.51 (0.13)} & 38.33 & 40.22 (0.30) & 23.71 (0.00) & \textbf{28.86 (0.10)} & 30.93 \\
\quad + BioGait & \textbf{53.17 (0.01)} & \textbf{37.04 (0.14)} & 35.94 (0.96) & \textbf{42.05} & \textbf{44.26 (0.67)} & \textbf{29.61 (0.30)} & 28.05 (0.79) & \textbf{33.97} \\
\specialrule{0.3pt}{2pt}{2pt}
MoMask & 50.93 (1.24) & 33.44 (1.37) & 34.75 (3.47) & 39.71 & 41.71 (0.26) & 25.71 (0.82) & 31.83 (2.28) & 33.08 \\
\quad + BioGait & \textbf{51.23 (1.45)} & \textbf{39.61 (0.82)} & \textbf{38.62 (1.04)} & \textbf{43.15} & \textbf{42.60 (0.76)} & \textbf{30.17 (0.87)} & \textbf{33.16 (0.33)} & \textbf{35.31} \\
\bottomrule
\end{tabular*}
\par\vspace{3pt}
\begin{minipage}{\textwidth}
\footnotesize
Macro-F1 (\%), reported as mean (SD) across two random seeds. BioGait uses concept conditioning and classification loss alone. Each protocol entry averages four cohort scores; Cross equivalently averages all 12 source--target pairs. Avg is the unweighted mean of the LOSO, Cross, and LODO protocol means. Bold marks the higher mean within each backbone pair, including ties. Three- and four-class scores use the same predictions and all test samples.
\end{minipage}
\end{table*}

\subsection{Baselines and Implementation Details}
\label{sec:implementation}

\subsubsection{Baselines}
Table~\ref{tab:main_results} pairs seven pretrained encoders with and without BioGait: POTR~\cite{martinez2021potr}, MixSTE~\cite{zhang2022mixste}, PoseFormerV2~\cite{zhao2023poseformerv2}, MotionBERT~\cite{zhu2023motionbert}, MotionAGFormer-S~\cite{mehraban2024motionagformer}, MotionCLIP~\cite{tevet2022motionclip}, and MoMask~\cite{guo2024momask}. Each pair shares the encoder, base classifier, splits, and training duration. BioGait adds the residual adapter and concept conditioner, so Table~\ref{tab:main_results} evaluates their combined effect. Section~\ref{sec:ablations} compares gait representations, fusion strategies, and temporal aggregation.

\subsubsection{Implementation}
\label{sec:network_implementation}
The six non-MoMask comparisons use 2,942 walks from 110 participants: 1,700 PD-GaM, 779 BMCLab, 381 T-SDU-PD, and 82 3DGait walks. Five offset-subsampled 30-Hz sequences per BMCLab walk yield 6,058 sequences overall. These are scored separately within the same participant split. Other cohorts retain their original frame rates. Each view uses a separate model.

\label{sec:concept_implementation}
\label{sec:concept_alignment}
Concepts are extracted at 30 Hz using neutral SMPL and second-order Savitzky--Golay smoothing over five frames. We use zero-based SMPL vertex indices 3216, 3226, and 3387 for the left foot and 6617, 6624, and 6787 for the right. Ground-plane fitting selects the slowest 65\% of the per-frame lowest foot landmarks and performs at most eight SVD fits. Residual rejection uses 2.75 times the median absolute deviation scaled by 1.4826, with the distance threshold clipped to [0.012, 0.08] m. Contact scales are $h_0=0.035$ m and $v_0=0.35$ m/s. Concepts are interpolated at motion timestamps and averaged over four frames for MoMask's temporal stride. Concept statistics use unique training walks.

Each conditioner is a 13--64--$2d$ multilayer perceptron (MLP) with GELU activation; non-MoMask adapters are $d$-to-$d$ linear layers.

\subsubsection{Training Configuration}
\label{sec:model_selection}

\textit{Matched MixSTE comparison.} MixSTE uses separate linear heads for back and side views, online rotation and mirroring, and view predictions obtained by averaging summed clip logits. Both arms share samples, participant splits, and the frozen encoder. BioGait adds an identity-initialized residual adapter and frame-wise conditioning, trained with the baseline classification loss. Both arms use AdamW with batch size 256 and learning rates 0.01 (back view) and 0.001 (side view); the corresponding losses are focal loss and weighted cross-entropy, with weight decay 0 and 0.001. Training follows the released cohort- and protocol-specific epoch counts, with learning-rate decay 0.99. We evaluate the final checkpoint.

\textit{Other encoder comparisons.} POTR uses 80-frame 3D skeleton clips; PoseFormerV2 and MotionAGFormer-S use 81-frame 2D pose clips; MotionBERT uses 90-frame 2D pose clips; MotionCLIP uses 60-frame 6D rotation clips. MotionAGFormer-S uses the Human3.6M-pretrained checkpoint. These comparisons follow MixSTE's splits, random seeds, fixed training schedules, linear classifier, and BioGait additions, with AdamW and the released cohort- and view-specific settings. Initial learning rates are 0.01 for PoseFormerV2, 0.001 for POTR, MotionAGFormer-S, and MotionCLIP, and 0.0001--0.001 for MotionBERT. Batch sizes are 64, 128, 64--128, 128, and 128--256, respectively. The configuration manifest lists training schedules, losses, and pretrained checkpoints. Encoder parameters and normalization buffers remain fixed. PoseFormerV2 and MotionCLIP condition a single clip feature on its mean valid concept vector; the other three use aligned frame concepts. POTR normalizes coordinates using training data only. POTR and MotionCLIP use majority voting across clips; PoseFormerV2, MotionBERT, and MotionAGFormer-S use the same two-view logit aggregation as MixSTE.

\textit{Matched MoMask comparison.}\label{sec:momask_main} We retain the released CARE-PD configurations and linear classifier~\cite{adeli2025carepd}, all 90 3DGait walks (6,066 input sequences overall), masked token averaging, and majority voting across 196-frame clips. BioGait adds an identity-initialized 512--128--512 residual adapter and token conditioning, trained with the same weighted classification loss.

Released BMCLab LOSO folds use 16 training participants, one test participant, and six omitted participants. In BMCLab, 3DGait, T-SDU-PD, and PD-GaM order, single-source training durations are 44, 37, 4, and 4 epochs; LODO training durations are 6, 8, 3, and 14 for the respective held-out cohorts, without validation-based checkpoint selection. AdamW uses learning rate 0.001, zero weight decay, batch size 128, weighted cross-entropy, and decay 0.99. In both arms, encoder parameters receive no gradients, but training-mode quantizer updates remain active. Motion normalization uses released cohort-specific statistics, including target-cohort statistics at evaluation; concepts use training walks only.

\section{Results}
\label{sec:results}

\subsection{Main Results}
\label{sec:main_results}

BioGait yields its largest average gains under single-source cross-dataset evaluation (Table~\ref{tab:main_results}). All seven encoders improve both macro-F1 metrics under Cross, with mean gains of 14.28 and 11.62 percentage points for three and four classes, respectively. Averaged across all encoders and protocols, the gains are 8.02 and 6.51 points. Six encoders also improve under each of LOSO and LODO. These comparisons measure the combined effect of residual adaptation and biomechanical conditioning.

\begin{table*}[!t]
\caption{Gait conditioning inputs with POTR.}
\label{tab:gait_descriptors}
\centering
\footnotesize
\setlength{\tabcolsep}{1.5pt}
\renewcommand{\arraystretch}{1.10}
\begin{tabular*}{\textwidth}{@{\extracolsep{\fill}}lcccA@{\hspace{8pt}}cccA@{}}
\toprule
 & \multicolumn{4}{c}{3-class Macro-F1 (\%)} & \multicolumn{4}{c}{4-class Macro-F1 (\%)} \\
\cmidrule(lr){2-5}\cmidrule(l){6-9}
Conditioning input & LOSO & Cross & LODO & Avg & LOSO & Cross & LODO & Avg \\
 & mean (SD) & mean (SD) & mean (SD) & mean (SD) & mean (SD) & mean (SD) & mean (SD) & mean (SD) \\
\midrule
Gait15 (15D) & 49.58 (0.03) & 33.99 (2.56) & \textbf{43.26 (0.77)} & 42.28 (0.59) & 43.90 (0.47) & 26.30 (2.32) & 33.86 (1.16) & 34.69 (0.23) \\
BioGait ($T\!\times\!13$) & \textbf{53.34 (1.46)} & \textbf{48.61 (2.48)} & 40.90 (1.09) & \textbf{47.62 (0.02)} & \textbf{44.80 (0.71)} & \textbf{37.69 (1.96)} & \textbf{36.03 (0.45)} & \textbf{39.51 (0.27)} \\
\bottomrule
\end{tabular*}
\par\vspace{3pt}
\begin{minipage}{\textwidth}
\footnotesize
Mean (SD) across two random seeds on the same 6,058 sequences, using classification loss alone. Gait15 is a local reimplementation with walk-level descriptors and a zero-padded 52-input conditioner. BioGait reuses Table~\ref{tab:main_results}, with aligned 13D inputs and a 13-input conditioner. Avg equally weights protocols per run. Bold marks the higher mean.
\end{minipage}
\end{table*}

\begin{figure}[!t]
\centering
\includegraphics[width=\columnwidth]{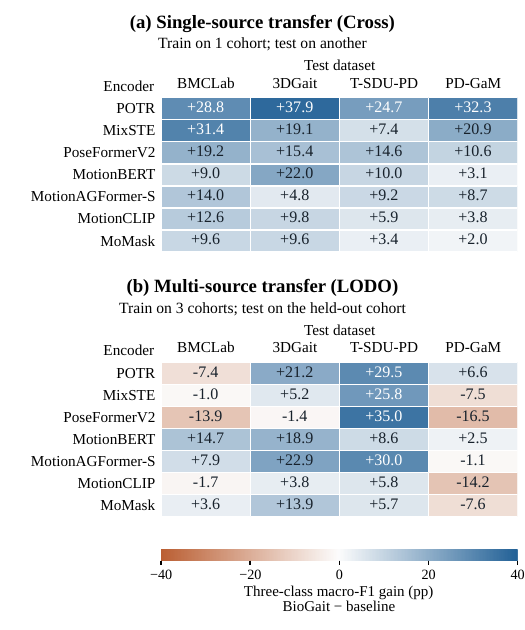}
\caption{Transfer gains from BioGait (Table~\ref{tab:main_results}). Values are mean changes in three-class macro-F1 across two random seeds; positive values favor BioGait. Cross averages three models trained on individual source cohorts; LODO trains jointly on all three.}
\label{fig:cohort_transfer}
\end{figure}

BioGait changes the relative performance of the pretrained representations. Under Cross, POTR improves from 17.70\% to 48.61\% in three-class macro-F1, whereas MoMask improves from 33.44\% to 39.61\%. POTR therefore moves from the lowest baseline Cross score to the highest score with BioGait. This change in ranking shows that the usefulness of a pretrained representation for clinical scoring depends on how gait information is incorporated, rather than its unadapted performance alone. The fusion study examines the contributions of adaptation and conditioning.

The smaller overall LODO gain combines stronger gains on some targets with losses on others (Fig.~\ref{fig:cohort_transfer}). Under Cross, the mean three-class gain is positive for every encoder on each target. Under LODO, the mean gain on T-SDU-PD increases from 10.72 to 20.06 points, with five encoders showing larger gains than under Cross. On PD-GaM, all seven encoders show smaller gains, and the mean changes from a gain of 11.64 points to a loss of 5.40 points. Cross and LODO change the training-source composition as well as the training protocol; these results identify where the benefit changes, without isolating which cohort characteristics cause it.

Average improvements do not extend to every setting. MotionAGFormer-S declines under LOSO and MotionCLIP under LODO, in both metrics and both runs. Within LOSO, declines also occur for MotionBERT on BMCLab and for MixSTE and PoseFormerV2 on BMCLab and PD-GaM. The resulting pattern is a consistent Cross benefit alongside encoder- and cohort-specific changes within the other protocols.

We also examine whether the aggregate improvements extend to score~3. Under LODO, score-3 F1 remains zero for MotionBERT and MotionAGFormer-S, with or without BioGait, on both PD-GaM and 3DGait. POTR improves on both cohorts, whereas MoMask improves on PD-GaM but declines from 26.79\% to zero on 3DGait. Thus, improved macro-F1 can coexist with failure to recognize the highest observed gait score. The distinction matters clinically because score~3 denotes assistance-dependent walking, while the available evidence comprises seven participants across two cohorts.

\subsection{Ablation Studies}
\label{sec:ablations}

The ablations examine the conditioning input, its integration with motion features, and the contribution of temporal alignment. An additional regression objective tests whether reconstructing the measurements provides further supervision.

\subsubsection{Gait Conditioning Inputs}
\label{sec:ablation_descriptors}
Table~\ref{tab:gait_descriptors} compares Gait15 conditioning with BioGait using the same POTR encoder, adapter, classifier, splits, and training durations. Gait15 implements 15 walk-level gait descriptors~\cite{adeli2025carepd}, which are repeated across clips and tokens. Training walks determine median imputation and standardization; the descriptors are zero-padded for a 52--64--256 conditioning MLP. BioGait uses aligned $T_{ij}\times13$ measurements, a 13--64--256 conditioner, and training-frame standardization, as in Table~\ref{tab:main_results}. Both configurations use the same 6,058 sequences, excluding eight 3DGait sequences without the skeleton data needed by Gait15.

BioGait improves over Gait15 in protocol-averaged performance, with the largest gains under single-source transfer. It exceeds Gait15 by 5.34 and 4.82 points in three- and four-class Avg. Gains are largest under Cross (14.62 and 11.38 points), with smaller gains under LOSO (3.77 and 0.91 points). Under LODO, BioGait's three-class mean is 2.36 points lower, while its four-class mean is 2.17 points higher. Each direction holds in both runs.

The reversal between the two LODO metrics reflects a change in performance across gait scores. Using the same predictions, score-3 F1 increases from 22.58\% to 67.49\% on PD-GaM and from zero to 18.18\% on 3DGait. These gains offset the lower average F1 over scores~0--2 when score~3 is included. Reporting both metrics exposes a trade-off that either metric alone would obscure.

This comparison evaluates complete conditioning configurations, including measurement definitions, temporal resolution, normalization, and conditioner input dimension. The temporal ablation below holds the measurements and conditioner architecture fixed to assess the additional value of temporally resolved inputs.

\begin{table*}[!t]
\caption{Fusion strategies with POTR.}
\label{tab:fusion_ablation}
\centering
\footnotesize
\setlength{\tabcolsep}{1.5pt}
\renewcommand{\arraystretch}{1.10}
\begin{tabular*}{\textwidth}{@{\extracolsep{\fill}}lcccA@{\hspace{8pt}}cccA@{}}
\toprule
 & \multicolumn{4}{c}{3-class Macro-F1 (\%), mean (SD)} & \multicolumn{4}{c}{4-class Macro-F1 (\%), mean (SD)} \\
\cmidrule(lr){2-5}\cmidrule(l){6-9}
Method & LOSO & Cross & LODO & Avg & LOSO & Cross & LODO & Avg \\
\midrule
Adapter only & 46.86 (1.12) & 18.32 (1.84) & 27.33 (0.16) & 30.84 (0.19) & 38.54 (1.84) & 14.25 (1.46) & 24.15 (0.19) & 25.65 (0.19) \\
\midrule
Concat + MLP & 51.94 (1.01) & 38.50 (5.40) & \textbf{44.06 (2.30)} & 44.83 (0.70) & 42.11 (0.44) & 29.53 (4.52) & 36.80 (1.67) & 36.15 (0.80) \\
Gated & 51.23 (1.48) & 39.06 (5.20) & 41.23 (2.54) & 43.84 (0.39) & 43.20 (1.24) & 30.22 (4.14) & 36.54 (1.73) & 36.65 (0.39) \\
Late fusion & 49.61 (3.41) & 32.63 (3.87) & 42.10 (0.78) & 41.44 (0.41) & 42.69 (2.43) & 25.52 (2.47) & \textbf{37.62 (0.71)} & 35.28 (0.25) \\
BioGait conditioning & \textbf{53.34 (1.46)} & \textbf{48.61 (2.48)} & 40.90 (1.09) & \textbf{47.62 (0.02)} & \textbf{44.80 (0.71)} & \textbf{37.69 (1.96)} & 36.03 (0.45) & \textbf{39.51 (0.27)} \\
\bottomrule
\end{tabular*}
\par\vspace{3pt}
\begin{minipage}{\textwidth}
\footnotesize
Mean (SD) across two random seeds. Avg equally weights the three protocols per run. All variants use classification loss alone. BioGait uses the POTR configuration in Table~\ref{tab:main_results}. Bold marks the highest mean among the listed methods. The concept-only comparison is reported in the text.
\end{minipage}
\end{table*}

\subsubsection{Fusion Strategy}
\label{sec:ablation_fusion}
Table~\ref{tab:fusion_ablation} uses POTR and the aligned 13D concepts of the main model. Motion-based variants use the same encoder initialization and adapter and classifier architectures; all variants use matched splits, random seeds, and training durations, using classification loss alone. The adapter-only control retains the residual adapter but receives no concept input; it therefore differs from the unadapted baseline in Table~\ref{tab:main_results}. POTR was selected after its largest Cross gain in an initial auxiliary-regression study.

Concatenation maps joined motion and concept vectors through a residual MLP. Gated fusion rescales tokens; BioGait conditioning predicts scales and offsets through Eq.~\eqref{eq:increment}~\cite{perez2018film}. These 64-hidden-unit MLPs initially preserve motion features. Late fusion equally averages clip-level probabilities from the motion classifier and a separate 64-unit MLP trained on clip-mean concepts. All variants use majority voting across clips.

Adding a residual adapter alone yields little Cross improvement with POTR; the larger gain appears when gait measurements condition the adapted features. Under Cross, the POTR baseline in Table~\ref{tab:main_results} scores 17.70\% in three-class macro-F1, and adapter only reaches 18.32\%; adding conditioning raises the score to 48.61\%. Across protocols, conditioning improves on adapter only by 16.78 and 13.86 points in three- and four-class Avg.

Among the listed fusion strategies, BioGait has the highest LOSO, Cross, and Avg means, with its largest margins over concatenation under Cross. Its Avg margins over concatenation are 2.79 and 3.36 points, increasing to 10.11 and 8.16 points under Cross. Both runs favor BioGait over all three fusion alternatives under Cross. The conditioner and concatenation MLP have similar parameter counts (17,536 versus 17,408), so this comparison associates the improvement with the integration mechanism rather than a substantially larger fusion network. In this setting, feature-wise conditioning uses the measurements more effectively than concatenating them with features or averaging independently predicted probabilities.

The ordering changes under LODO: concatenation has the highest listed three-class mean (44.06\%), and late fusion the highest four-class mean (37.62\%); BioGait reaches 40.90\% and 36.03\%. The concept-only classifier exceeds BioGait under LODO (50.19\% and 43.23\%) and in Avg (48.37\% and 40.13\%). Thus, the measurements carry predictive information that a joint motion model does not always improve upon. The favorable Cross result supports conditioning for the evaluated single-source transfers, rather than a uniform advantage for combining the two representations.

A complementary MoMask comparison also favors BioGait under Cross, but its Avg margins over late fusion are only 0.42 and 0.12 points, with the four-class difference changing sign between runs. Late fusion and concept only both outperform BioGait under LODO. The larger POTR margins therefore do not characterize every backbone.

\subsubsection{Temporal Alignment}
\label{sec:ablation_alignment}
The benefit of retaining within-clip temporal variation depends on the encoder and evaluation protocol. To assess this effect, we compare the original $T_{ij}\times13$ inputs with a 13D mean of the same concepts within each clip, broadcast to all valid positions. Both arms retain the same 13-input conditioner, model, and training settings. This removes within-clip temporal variation while retaining the same measurements, whereas Table~\ref{tab:gait_descriptors} also changes the measurement definitions. With POTR and classification loss alone, aligned concepts improve three- and four-class F1 over clip means by 0.62 and 0.68 points under LOSO and 0.45 and 0.47 under Cross. Under LODO, clip means instead improve F1 from 40.90\% and 36.03\% to 44.67\% and 37.94\%. Their three-protocol averages are higher: 48.52\% and 39.76\%, versus 47.62\% and 39.51\% for aligned concepts.

With MoMask, aligned concepts yield higher means under Cross and LODO, while clip means improve both metrics under LOSO. Across all three protocols, aligned concepts gain 0.10 and 0.20 points for three and four classes. These comparisons retain much of the predictive performance after averaging within a clip.

\subsubsection{Auxiliary Supervision}
\label{sec:ablation_supervision}
Auxiliary concept regression provides no consistent improvement in protocol-averaged performance. We test this objective by augmenting BioGait with a linear head that predicts the 13 standardized concepts from the adapted motion features $h_{ijt}$ before conditioning. Its SmoothL1 loss is averaged over covered positions and channels within each clip, then across clips, and added to the classification loss with weight 1. All other settings are unchanged. For POTR, this changes three- and four-class Avg from 47.62\% and 39.51\% to 47.41\% and 39.31\%. For MoMask, the corresponding changes are from 43.15\% and 35.31\% to 43.14\% and 35.43\%. BioGait therefore uses classification loss alone.

\subsection{Concept Sensitivity Analysis}
\label{sec:concept_sensitivity}

\begin{table}[!htbp]
\caption{Macro-F1 decrease after replacing concept groups with their training means (MoMask).}
\label{tab:concept_sensitivity}
\centering
\definecolor{sensGain}{HTML}{92C5DE}
\definecolor{sensDrop}{HTML}{F4A582}
\small
\setlength{\tabcolsep}{2pt}
\renewcommand{\arraystretch}{1.1}
\begin{tabular*}{\columnwidth}{@{\extracolsep{\fill}}lrrr@{}}
\toprule
Replaced group & LOSO & Cross & LODO \\
\midrule
\multicolumn{4}{c}{3-class, mean (SD)} \\
\addlinespace[2pt]
Pelvis velocity & \cellcolor{sensDrop!19.2}+1.73 (0.47) & \cellcolor{sensDrop!15.4}+1.39 (0.88) & \cellcolor{sensDrop!40.3}+3.63 (0.32) \\
Foot movement & \cellcolor{sensDrop!34.7}+3.12 (0.40) & \cellcolor{sensDrop!28.2}+2.54 (0.36) & \cellcolor{sensDrop!69.0}+6.21 (0.76) \\
Arm swing & \cellcolor{sensGain!4.7}$-0.42$ (0.73) & \cellcolor{sensDrop!16.9}+1.52 (0.77) & \cellcolor{sensDrop!6.4}+0.58 (1.35) \\
Posture/heading & \cellcolor{sensGain!4.7}$-0.42$ (1.99) & \cellcolor{sensGain!2.1}$-0.19$ (0.43) & \cellcolor{sensDrop!4.0}+0.36 (0.26) \\
\addlinespace[2pt]
All concepts & \cellcolor{sensDrop!73.6}+6.62 (4.92) & \cellcolor{sensDrop!34.6}+3.11 (1.63) & \cellcolor{sensDrop!95.9}+8.63 (1.36) \\
\midrule
\multicolumn{4}{c}{4-class, mean (SD)} \\
\addlinespace[2pt]
Pelvis velocity & \cellcolor{sensDrop!16.0}+1.44 (0.04) & \cellcolor{sensDrop!11.4}+1.03 (0.68) & \cellcolor{sensDrop!30.8}+2.77 (0.27) \\
Foot movement & \cellcolor{sensDrop!28.9}+2.60 (0.51) & \cellcolor{sensDrop!22.3}+2.01 (0.26) & \cellcolor{sensDrop!51.7}+4.65 (0.63) \\
Arm swing & \cellcolor{sensDrop!0.2}+0.02 (0.49) & \cellcolor{sensDrop!9.3}+0.84 (0.51) & \cellcolor{sensGain!5.4}$-0.49$ (1.52) \\
Posture/heading & \cellcolor{sensDrop!3.8}+0.34 (1.36) & \cellcolor{sensGain!3.1}$-0.28$ (0.12) & \cellcolor{sensGain!0.4}$-0.04$ (0.96) \\
\addlinespace[2pt]
All concepts & \cellcolor{sensDrop!71.4}+6.43 (2.94) & \cellcolor{sensDrop!25.7}+2.31 (1.44) & \cellcolor{sensDrop!70.2}+6.32 (1.58) \\
\bottomrule
\end{tabular*}
\par\vspace{4pt}
{\footnotesize\setlength{\tabcolsep}{1.5pt}
\begin{tabular*}{\columnwidth}{@{\extracolsep{\fill}}lrrrrrrr@{}}
F1 drop (pp) & \cellcolor{sensGain}$-9$ & \cellcolor{sensGain!66.7}$-6$ & \cellcolor{sensGain!33.3}$-3$ & 0 & \cellcolor{sensDrop!33.3}+3 & \cellcolor{sensDrop!66.7}+6 & \cellcolor{sensDrop}+9 \\
\end{tabular*}}
\par\vspace{3pt}
\begin{minipage}{\columnwidth}
\footnotesize
Decrease from BioGait in percentage points, reported as mean (SD) across two random seeds. Orange: F1 decreases; blue: F1 increases. Both class settings share the same color scale. Model weights and motion inputs remain fixed. Cohort aggregation follows Table~\ref{tab:main_results}.
\end{minipage}
\end{table}

We assess grouped input sensitivity by replacing each concept group from Section~\ref{sec:concepts} with its training-set mean during inference. We use MoMask from Table~\ref{tab:main_results} on 6,066 sequences under all three protocols. Selected standardized channels are set to zero at valid tokens; motion inputs, other channels, masks, and weights remain fixed. We also replace all 13 channels together.

Table~\ref{tab:concept_sensitivity} shows consistent dependence on foot and pelvis measurements. Foot replacement reduces three-class macro-F1 by 3.12, 2.54, and 6.21 points under LOSO, Cross, and LODO; pelvis replacement reduces it by 1.73, 1.39, and 3.63 points. Both groups reduce cohort-averaged F1 in both runs and metrics across all three protocols. Arm and posture effects are smaller and less consistent, including cases where replacement improves F1. Among these groups, foot and pelvis information has the most reproducible effect on the model's predictions.

Dependence on an input is distinct from the gain achieved by adding BioGait. For MoMask, replacing foot information causes a larger three-class drop under LODO than Cross (6.21 versus 2.54 points), although the main BioGait gain is smaller under LODO (3.87 versus 6.16 points). The intervention measures reliance within an already trained model; it does not estimate the gain from training with that group alone. Replacing all concepts lowers F1 by 6.62, 3.11, and 8.63 points across the three protocols. Correlated channels, unequal group sizes, and the fixed-model replacement procedure preclude interpreting these decrements as additive clinical importance or causal effects of changing a patient's gait.

\section{Discussion}
\label{sec:discussion}
The results support biomechanical measurements as conditioning inputs for adapting pretrained motion features to clinical gait scoring. BioGait obtains these measurements from the available body reconstructions, requiring neither an additional sensor stream nor clinician-provided concept labels. The most consistent gains occur in single-source transfer, indicating that explicit gait information can aid adaptation across the evaluated collection settings. The POTR adapter-only comparison further shows that additional trainable projection alone does not account for the observed gain.

The ablations distinguish the value of supplying gait information from the value of preserving its temporal detail. BioGait's protocol-averaged advantage over Gait15 concerns complete conditioning configurations, which differ in measurement definitions, temporal resolution, normalization, and input dimension. In the matched alignment study, averaging concepts within a clip retains similar or higher protocol averages, depending on the backbone. Auxiliary regression likewise provides no consistent gain. These findings place the strongest support on using measurements as adaptation inputs. Group replacement identifies foot and pelvis measurements as consistently used inputs, while measuring model dependence rather than providing a clinical explanation of an individual's score.

The usefulness of combining motion features and measurements depends on the training protocol and underlying representation. Concept-only classifiers outperform BioGait under LODO on POTR and MoMask, while the conditioning results are stronger under Cross. The contrasting LODO changes on T-SDU-PD and PD-GaM further show that the benefit varies by target cohort. Together, these patterns delimit where integration is useful in the evaluated settings. They do not isolate the respective effects of patient composition, acquisition conditions, and training-source diversity.

Clinical interpretation is constrained by reconstruction error, untested sensitivity to ground-plane estimation, and cohort differences in diagnosis and scoring rubric. Retaining numerical UPDRS and MDS-UPDRS scores does not establish equivalence between the scales. Score~3 covers seven participants across two cohorts. Including this score changes the ranking in the Gait15 comparison, yet some encoders still fail to recognize it. Broader severity coverage and prospective evaluation are needed to assess reliable prediction of assistance-dependent gait.

MoMask retains target-cohort motion normalization and training-mode quantizer updates in both comparison arms, so its evaluation includes information about the target input distribution. The other encoders retain frozen normalization buffers. Reported SD measures variation across two training seeds, not uncertainty across patients or institutions. In particular, the small Avg SD can result from opposing changes across protocols; it does not establish precise performance estimates for a new clinical population.

\section{Conclusion}
\label{sec:conclusion}
BioGait uses 13 biomechanical measurements to guide residual adaptation of pretrained motion features for Parkinsonian gait-score prediction. Across four institutional cohorts and seven encoders, the largest and most consistent average gains occur in single-source transfer. The results support explicit gait measurements as useful inputs for adapting pretrained representations to clinical scoring, with benefits that depend on the encoder and evaluation protocol. Broader severity coverage and prospective evaluation remain necessary to establish clinical utility.

\bibliographystyle{IEEEtran}
\bibliography{references}

\end{document}